\documentclass[10pt]{article}%
\usepackage[preprint]{tmlr}

\usepackage[T1]{fontenc}
\usepackage[utf8]{inputenc}
\usepackage{amsmath,amssymb,amsthm}
\usepackage{graphicx}
\usepackage{float}
\usepackage{bm}
\usepackage{booktabs}
\usepackage{microtype}
\usepackage{hyperref}
\usepackage{xcolor}
\usepackage{url}
\graphicspath{{figures/}}
\AtBeginEnvironment{table}{\setlength{\belowcaptionskip}{6pt}}

\hypersetup{colorlinks=true,linkcolor=blue,citecolor=blue,urlcolor=blue}

\newtheorem{theorem}{Theorem}
\newtheorem{proposition}[theorem]{Proposition}
\newtheorem{corollary}[theorem]{Corollary}

\title{How Much Must a Diffusion Network Amplify Its Input?\\ Bounds and Measurements\\ for Noise and Clean-Data Prediction}

\author{\name Yuta Endo \email yutaendo27st@gmail.com\\
      \addr Graduate School of Engineering\\
      Kochi University of Technology
      \AND
      \name Michikazu Kobayashi \email kobayashi.michikazu@kochi-tech.ac.jp\\
      \addr School of Engineering Science\\
      Kochi University of Technology}

\begin{document}

\maketitle

\begin{abstract}
Diffusion models are trained to predict the noise added to the data, the clean data, or a combination of the two.
These targets are interconvertible by a fixed formula, yet the choice matters in practice.
Existing analyses of why it matters rely on specific data or network models.
The noise is the difference between the noisy input and the clean data, divided by the noise level.
We prove that, where the data hardly vary, as at background pixels, a network that predicts the noise must amplify changes of its input by about the inverse of the noise level.
A network that predicts the clean data needs, on average, no amplification, because the conversion formula performs the division.
Both results hold for every data distribution with finite covariance.
If a noise predictor supplies only a fraction of this amplification, its squared error at such a pixel is at least the square of the missing fraction.
With noise prediction, our U-Nets attain the required amplification.
Our multilayer perceptrons learn it only slowly when one network covers a wide range of noise levels.
Dividing the input by the noise level applies this amplification before the network, and a multilayer perceptron then comes close to the required amount.
The input scaling, together with the prediction target, therefore decides how much a diffusion network must amplify its input.
\end{abstract}

\section{Introduction}
\label{sec:introduction}
\begingroup\renewcommand{\thefootnote}{}\footnotetext{Large language models were used in preparing this paper, including for drafting text, writing training and analysis code, and assisting with derivations. The authors verified all content and take full responsibility for it.}\endgroup

Diffusion models learn a family of denoising maps indexed by noise level and use these maps to transform noise into data~\citep{sohlDickstein2015deep,song2019generative,ho2020denoising,song2021score}.
The regression target used to train the denoiser is not unique: a network may predict the injected noise $\varepsilon$, the clean data $x_0$, or a linear combination of the two.
Because each of these quantities can be computed from the others, the choice of prediction target may seem not to matter.
A growing body of work shows that it does: the preferred target depends on data dimensionality, architecture, and loss weighting~\citep{karras2022elucidating,li2026back,jin2026understanding,gagneux2026training}, and several recent analyses attribute the difference to what the network has to compute for each target~\citep{kang2026burden,fu2026equivalent,martin2026beyond,luo2026kills,liang2026residual}.

We ask how much the network's output has to change when its input changes along a given direction, such as a single pixel or a pattern across pixels.
A noisy input is $x=x_0+\sigma\varepsilon$ (the variance-exploding form), where $\sigma$ is the noise level, so the two targets are related by
\begin{equation}
    \varepsilon=\frac{x-x_0}{\sigma}.
    \label{eq:intro_relation}
\end{equation}
A network that predicts the noise has to carry out the division by $\sigma$ itself.
Take a pixel whose clean value is the same in every image, such as a background pixel.
There the input is that value plus noise, so the network has to amplify the deviation of its input by $1/\sigma$, a factor that grows without bound as the noise level decreases.
A network that predicts the clean data is spared this, because the division is applied to its output by a fixed formula and does not have to be learned; the same formula amplifies the errors of its output by $1/\sigma$.
Whether this asymmetry affects prediction accuracy depends on three questions: how strongly the best possible predictor amplifies its input and along which directions, what a predictor loses when it falls short of that amplification, and whether trained networks attain it.

\begin{figure}[t]
    \centering
    \includegraphics[width=0.84\textwidth]{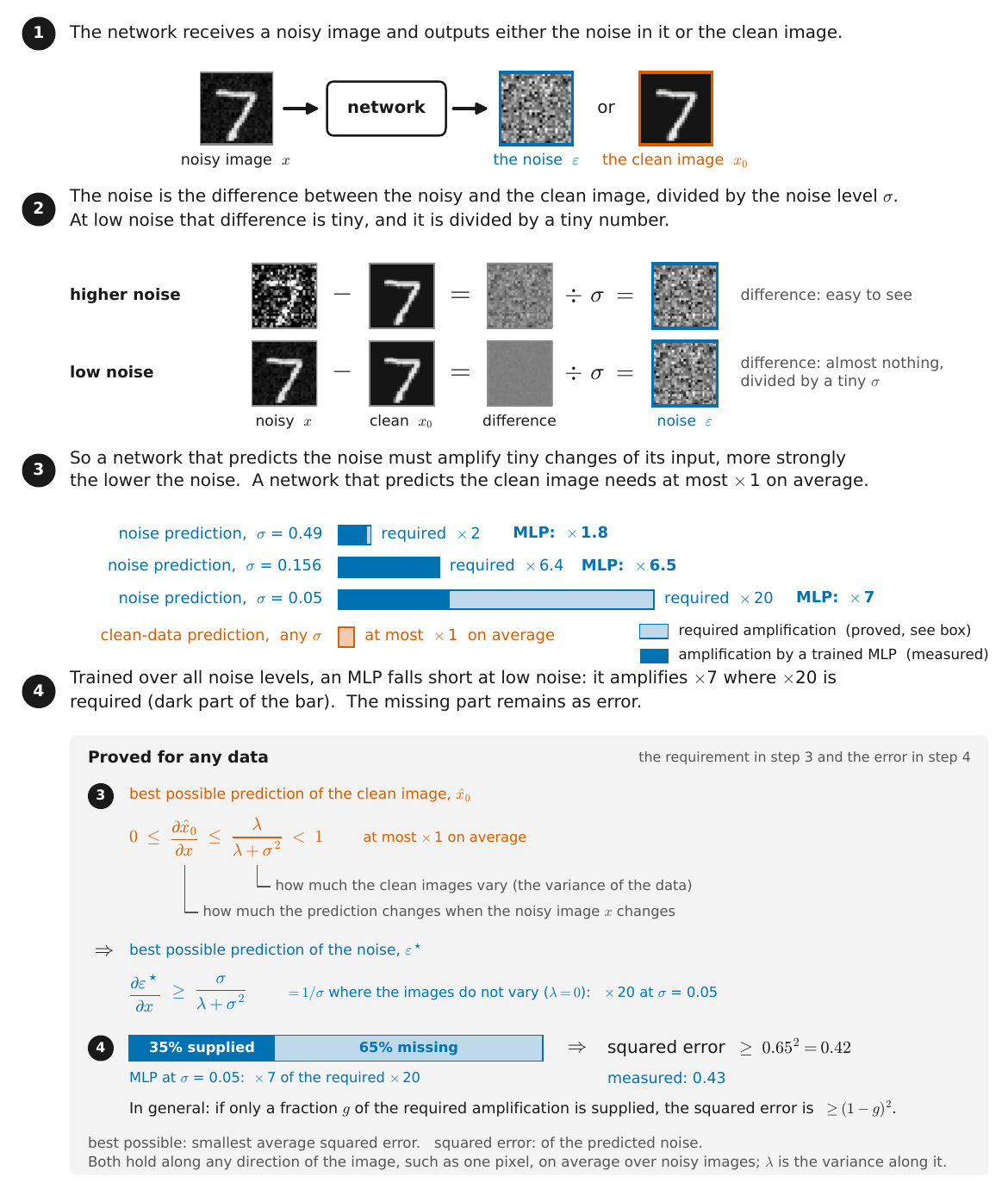}
    \caption{
    Predicting the noise requires the network to amplify its input by $1/\sigma$; predicting the clean data does not.
    \textbf{1.} A denoising network receives $x=x_0+\sigma\varepsilon$ and outputs either the noise $\varepsilon$ or the clean data $x_0$.
    \textbf{2.} The noise is $(x-x_0)/\sigma$, shown for $\sigma=0.49$ and $\sigma=0.05$.
    \textbf{3.} Where the data do not vary from image to image, the output of a noise predictor must change $1/\sigma$ times as much as its input (full bars). A clean-data predictor needs no amplification on average.
    Dark bars: measured amplification by an $\varepsilon$-prediction MLP on MNIST, along the directions in which the images hardly vary (Section~\ref{sec:experimental_protocol}).
    \textbf{4.} The missing amplification appears as error.
    The box states Theorem~\ref{thm:gain} and Proposition~\ref{thm:price}.
    }
    \label{fig:concept}
\end{figure}

Our first result answers the first question for every data distribution with finite covariance (Theorem~\ref{thm:gain}).
Consider one pixel, and let $\lambda$ be the variance of its clean value across images.
Suppose that its noisy value changes by a small amount.
The optimal clean-data prediction at that pixel, the one with the smallest expected squared error, then changes on average by between $0$ and $\lambda/(\lambda+\sigma^2)$ times that amount, which is always less than the amount itself.
The optimal noise prediction changes on average by at least $\sigma/(\lambda+\sigma^2)$ times that amount, which approaches $1/\sigma$ when the pixel varies much less than the noise.
The same bounds hold for any pattern across pixels, that is, along any direction $v$ of the input with data variance $\lambda_v$, and directions of low variance are numerous in image data (Table~\ref{tab:spectrum}).
Our second result answers the second question (Proposition~\ref{thm:price}): if a noise predictor amplifies its input by only a fraction $g$ of the required $1/\sigma$, its squared error at that pixel is at least $(1-g)^2$, where the noise has variance one.
We call $g$ the \emph{gain}.
Figure~\ref{fig:concept} summarizes the argument.

The third question is empirical.
We convert every trained model to a noise predictor and measure its gain from forward passes on held-out data (Section~\ref{sec:directional_gain}).
With clean-data prediction, the conversion supplies the amplification, so the gain is near one.
With noise prediction, the U-Nets attain nearly all of it.
The multilayer perceptrons (MLPs) attain less than half of it at low noise.
The deficit explains nearly all of their error where the images hardly vary (Section~\ref{sec:price_results}).

Further experiments show when this deficit appears.
The models above use the input scaling of \citet{karras2022elucidating} (EDM), which divides the input by $(\sigma^2+\sigma_d^2)^{1/2}$ for a fixed data scale $\sigma_d$ and leaves the amplification to the network.
With this scaling, the MLP has no deficit when trained at a single noise level, and the deficit grows when the same number of updates is spread over a wider range of levels.
Dividing the input by $\sigma$ instead, so that the network need not amplify it, removes most of the deficit.
Longer training shrinks it only slowly.

Our contributions are fourfold:
\begin{enumerate}
    \item
    We bound the gain of the optimal predictor along each direction, for every data distribution with finite covariance, and derive what the network itself has to supply for each prediction target (Section~\ref{sec:theory}).

    \item
    We prove that the error of any noise predictor along a direction is at least $(1-g)^2$ (Section~\ref{sec:price}).

    \item
    We measure the gain direction by direction from forward passes, using Stein's identity as in Monte Carlo risk estimation~\citep{efron2004estimation,ramani2008monte}, for MLPs on three datasets and a convolutional network (CNN) and U-Nets on two (Section~\ref{sec:experimental_protocol}).

    \item
    Through controlled experiments, we show how the gain at low noise depends on the prediction target, the input scaling, the loss, and the range of noise levels learned jointly (Section~\ref{sec:results}).
\end{enumerate}

\section{Related Work and Positioning}
\label{sec:related_work}

\paragraph{Prediction targets, preconditioning, and loss weighting.}
\citet{ho2020denoising} popularized prediction of the injected noise,
\citet{salimans2022progressive} introduced $v$-prediction, \citet{hoogeboom2023simple} adopted it for high-resolution pixel-space diffusion, and \citet{karras2022elucidating} introduced a preconditioning that combines noise-dependent input scaling, output scaling, and a skip connection.
Under the variance-exploding perturbation, $\|\hat{x}_0-x_0\|_2^2=\sigma^2\|\hat{\varepsilon}-\varepsilon\|_2^2$, so the choice of loss space is also a choice of noise-level weighting~\citep{kingma2021variational,kingma2023understanding,hang2023efficient}.
Several studies investigate when particular targets are preferable: \citet{li2026back} argue for clean-data prediction in high-dimensional pixel spaces, \citet{jin2026understanding} relate the preferred mixture of data and noise targets to ambient and intrinsic dimension, and \citet{gagneux2026training} and \citet{kim2026analyzing} separate output parameterization from loss weighting.
Clean-data prediction has also been adopted for few-step modality translation~\citep{zeng2026dsadiff}.

\paragraph{Jacobians and the low-noise regime.}
The Jacobian of the Bayes-optimal denoiser equals the posterior covariance divided by $\sigma^2$~\citep{efron2011tweedie,kadkhodaie2024generalization,manor2024posterior}, and Jacobians of trained denoisers have been used to study their local structure~\citep{mohan2020robust,kadkhodaie2024generalization,graikos2026spectral} and the phases of generation~\citep{gagneux2025generation}.
Denoisers that generalize resemble linear, Gaussian-optimal ones~\citep{li2024understanding}.
Near zero noise, the score diverges along directions orthogonal to the data support~\citep{chen2023score,lu2023mathematical}.
\citet{lu2023mathematical} therefore learn the conditional mean of the clean data, which remains bounded.
\citet{song2020improved} divided the score network's output by $\sigma$, noting that such a rescaling is hard for deep networks to learn.
\citet{kingma2021variational} added Fourier features of the input to a noise predictor so that it responds to small changes of its input.
\citet{wang2025analytical} show that the generated variance of a linear denoiser converges along each principal mode in a time inversely proportional to the data variance, and that this ordering persists in MLP-based U-Nets but not in convolutional ones.
\citet{zeng2025flow} show that, for a fixed clean sample, the velocity target has a diverging input-to-target sensitivity at low noise and describe the gain it demands along noise directions.
\citet{yang2024lipschitz} study singularities in the time variable and \citet{lee2026notall} the amplification of prediction errors by output conversion in training-free guidance, rather than the input Jacobian at fixed noise level.

\paragraph{Required amplification in recent analyses.}
The closest results to ours rest on Gaussian data, affine estimates, or linear input maps.
\citet{fu2026equivalent} report that, for Gaussian latents, the optimal clean predictor attenuates a low-variance direction while the optimal velocity predictor carries a large residual slope that an analytic readout can supply.
\citet{luo2026kills} derive the corresponding affine estimate along principal components of image patches, without assuming Gaussian data. \citet{martin2026beyond} compare targets direction by direction through a directional signal-to-noise ratio.
\citet{kang2026burden} and \citet{kim2026analyzing} show that a linear input bottleneck, followed by any computation, imposes an error floor on noise prediction that clean-data prediction avoids.
\citet{jin2026understanding} solve a linear model with a weight shared across noise levels, whose component orthogonal to the data subspace is a ratio of moments of the noise schedule.

\paragraph{Positioning.}
Relative to these analyses, we bound the gain of the optimal, generally nonlinear, predictor for any data with finite covariance (Theorem~\ref{thm:gain}).
Because the best estimator is never worse than the best linear one, the slopes of those Gaussian and affine analyses bound the average slope of the optimal predictor for any data.
We also bound the error of any predictor with a gain deficit (Proposition~\ref{thm:price}) and measure the directional gain of trained networks under controlled changes of prediction target, input scaling, loss, and noise range.

\section{The Amplification Required by Each Prediction Target}
\label{sec:theory}

This section makes the argument of Figure~\ref{fig:concept} precise.

\subsection{Expressing every model as a noise predictor}
\label{sec:common_coordinates}

Our analysis uses the variance-exploding (VE) perturbation
\begin{equation}
    x=x_0+\sigma\varepsilon,\qquad \varepsilon\sim\mathcal N(0,I),\qquad \sigma>0,
    \label{eq:ve_perturbation}
\end{equation}
where $x_0\in\mathbb R^{d}$ has covariance $\Sigma$ and is independent of $\varepsilon$.
Following \citet{karras2022elucidating}, the raw network $F_\theta$ receives a scaled input and a noise condition: $f_\theta(x,\sigma)=F_\theta(c_{\mathrm{in}}x,c_{\mathrm{noise}})$, with $c_{\mathrm{in}}=1/s$, $s=(\sigma^2+\sigma_d^2)^{1/2}$, $c_{\mathrm{noise}}=\tfrac14\log\sigma$, and a fixed data scale $\sigma_d>0$.
We treat $\sigma_d$ as a hyperparameter (Table~\ref{tab:training_settings}).
We evaluate every model as a noise predictor,
\begin{equation}
    \varepsilon\text{-prediction}:\quad
    \hat\varepsilon(x,\sigma)=f_\theta(x,\sigma),
    \qquad\qquad
    x_0\text{-prediction}:\quad
    \hat\varepsilon(x,\sigma)=\frac{x-f_\theta(x,\sigma)}{\sigma},
    \label{eq:common_eps_x0_output}
\end{equation}
and all Jacobians are derivatives of these converted maps with respect to $x$ at fixed $\sigma$.
With $J_F$ the Jacobian of $F_\theta$ with respect to its scaled input,
\begin{equation}
    \varepsilon\text{-prediction}:\quad
    J_{\hat\varepsilon}=c_{\mathrm{in}}J_F,
    \qquad\qquad
    x_0\text{-prediction}:\quad
    J_{\hat\varepsilon}=\frac{I-c_{\mathrm{in}}J_F}{\sigma}.
    \label{eq:jacobians}
\end{equation}
The Jacobian $J_{\hat\varepsilon}$ describes how the predicted noise changes with the input at $x$.
With $\varepsilon$-prediction it comes entirely from the learned network, whereas with $x_0$-prediction the conversion contributes the term $I/\sigma$.

\subsection{Directional gain and error}
\label{sec:directional_gain}

To compare a predictor with the requirement, we need one number per direction that states how much of the injected noise the predictor returns.
For a noise predictor $\hat\varepsilon$ and a unit vector $v$, we define the \emph{gain} and the \emph{error} along $v$,
\begin{equation}
  g_v(\hat\varepsilon)=\mathbb E\bigl[\langle v,\hat\varepsilon\rangle\langle v,\varepsilon\rangle\bigr]
  =\sigma\,\mathbb E\bigl[v^{\top}J_{\hat\varepsilon}(x,\sigma)\,v\bigr],
  \qquad
  e_v(\hat\varepsilon)=\mathbb E\bigl[\langle v,\hat\varepsilon-\varepsilon\rangle^2\bigr].
  \label{eq:gain}
\end{equation}
The expectations are over $x_0$ and $\varepsilon$ at a fixed noise level $\sigma$, on which $g_v$ and $e_v$ depend.
The first expression is a covariance; since $\langle v,\varepsilon\rangle$ has unit variance, $g_v$ is the regression coefficient of the prediction on the injected noise along $v$.
The second is Stein's identity~\citep{stein1981estimation}, valid for weakly differentiable predictors with integrable Jacobian: the noise enters the input as $\sigma\varepsilon$, so a covariance with $\varepsilon$ equals $\sigma$ times the average slope $\mathbb E[v^{\top}J_{\hat\varepsilon}v]$ along $v$.
The gain is this slope in units of $1/\sigma$.
The map $x\mapsto x/\sigma$ has gain one in every direction, and predicting zero has gain zero and error one.

For a stated set of directions, $g$ and $e$ without a subscript denote the averages of $g_v$ and $e_v$ over the set.
Averaging over an orthonormal basis of all $d$ directions gives the projection coefficient $r(\sigma)=d^{-1}\mathbb E\langle\hat\varepsilon,\varepsilon\rangle$ and the per-coordinate mean-squared error $\operatorname{MSE}(\hat\varepsilon)$.

\subsection{Gain of the optimal predictor}
\label{sec:bayes_response}

Let $m(x,\sigma)=\mathbb E[x_0\mid x]$ be the Bayes-optimal clean-data predictor, that is, the one with the smallest expected squared error.
Under squared error, the optimal noise predictor is $\varepsilon^\star(x,\sigma)=\mathbb E[\varepsilon\mid x]=(x-m(x,\sigma))/\sigma=-\sigma\nabla_x\log p_\sigma(x)$, with $p_\sigma$ the density of $x$~\citep{robbins1956empirical,aishima2026theoretical}, and the Jacobian of $m$ is the posterior covariance divided by $\sigma^2$~\citep{efron2011tweedie,kadkhodaie2024generalization,manor2024posterior}, so that
\begin{equation}
    J_{\varepsilon^\star}(x,\sigma)
    =\frac{I-J_m(x,\sigma)}{\sigma},
    \qquad
    J_m(x,\sigma)=\frac{\operatorname{Cov}(x_0\mid x)}{\sigma^2}.
    \label{eq:bayes_response_covariance}
\end{equation}
The optimal noise predictor thus has the Jacobian $I/\sigma$ minus a term proportional to the uncertainty about $x_0$ that remains given $x$.
The following theorem bounds this term direction by direction.

\begin{theorem}[Required gain]
\label{thm:gain}
Let $v$ be a unit vector and $\lambda_v=v^{\top}\Sigma v$ the variance of the data along $v$.
For every data distribution with finite covariance and every $\sigma>0$,
\begin{equation}
  0\ \le\ \mathbb E\bigl[v^{\top}J_m\,v\bigr]\ \le\ \frac{\lambda_v}{\lambda_v+\sigma^2},
  \qquad\text{equivalently}\qquad
  \frac{\sigma^2}{\lambda_v+\sigma^2}\ \le\ g_v(\varepsilon^\star)\ \le\ 1,
  \label{eq:required}
\end{equation}
and $e_v(\varepsilon^\star)=1-g_v(\varepsilon^\star)$.
The lower bound on the slope of $m$ holds at every $x$; the other bounds hold on average over $x$.
\end{theorem}

The proof (Appendix~\ref{app:proof_gain}) combines Eq.~\eqref{eq:bayes_response_covariance} with the fact that the minimum mean-squared error of estimating $\langle v,x_0\rangle$ is at most that of the best linear estimate from $\langle v,x\rangle$~\citep{guo2011estimation}.
For Gaussian data the lower bound on $g_v(\varepsilon^\star)$ is attained along the principal directions, which recovers the Gaussian analyses discussed in Section~\ref{sec:related_work}.

By Theorem~\ref{thm:gain}, the slope of the optimal clean-data predictor is at most one on average over noisy inputs.
That of the optimal noise predictor is $g_v(\varepsilon^\star)/\sigma\ge\sigma/(\lambda_v+\sigma^2)$, which approaches $1/\sigma$ along every direction in which the data vary much less than the noise ($\lambda_v\ll\sigma^2$).
If the data are constant along a direction, as on the border pixels of MNIST, then $g_v(\varepsilon^\star)=1$ at every noise level and the spectral norm of the optimal Jacobian is at least $1/\sigma$; this case is the known divergence of the score orthogonal to the data support~\citep{chen2023score}.
To count the directions that carry this requirement, we sum Eq.~\eqref{eq:required} over the principal directions of $\Sigma$, with eigenvalues $\lambda_i$:
\begin{equation}
  1-\frac{d_{\mathrm{eff}}(\sigma)}{d}\ \le\ r^\star(\sigma)\ \le\ 1,
  \qquad
  d_{\mathrm{eff}}(\sigma)=\sum_{i=1}^{d}\frac{\lambda_i}{\lambda_i+\sigma^2},
  \label{eq:deff}
\end{equation}
where $r^\star$ is the projection coefficient of $\varepsilon^\star$.
The effective dimension $d_{\mathrm{eff}}(\sigma)$ measures the extent to which the data variance dominates the noise variance across principal directions.
Its complement, $d-d_{\mathrm{eff}}(\sigma)$, provides a lower bound on the sum of the optimal directional gains (Table~\ref{tab:spectrum}).
Each direction contributes $\sigma^2/(\lambda_i+\sigma^2)$ to this bound, which approaches one when $\lambda_i\ll\sigma^2$.
For variance-preserving perturbations $x=\alpha x_0+\sigma\varepsilon$, the bounds on $g_v(\varepsilon^\star)$ hold with $\lambda_v$ replaced by $\alpha^2\lambda_v$, and the slope of the clean-data predictor is bounded by $1/\alpha$ instead of one (Appendix~\ref{app:proof_gain}).

\begin{table}[t]
\centering
\caption{Share of principal directions in which the data vary less than the noise ($\lambda_i<\sigma^2$) and normalized effective dimension $d_{\mathrm{eff}}(\sigma)/d$ of Eq.~\eqref{eq:deff}, computed from the training-set covariance. By Theorem~\ref{thm:gain}, the projection coefficient of the optimal noise predictor is at least $1-d_{\mathrm{eff}}/d$.}
\label{tab:spectrum}
\begin{tabular}{lcccccc}
\toprule
 & \multicolumn{3}{c}{Share with $\lambda_i<\sigma^2$} & \multicolumn{3}{c}{$d_{\mathrm{eff}}(\sigma)/d$}\\
\cmidrule(lr){2-4}\cmidrule(lr){5-7}
Dataset ($d$) & $\sigma=0.05$ & $\sigma=0.2$ & $\sigma=0.5$ & $\sigma=0.05$ & $\sigma=0.2$ & $\sigma=0.5$\\
\midrule
MNIST ($784$) & $46\%$ & $85\%$ & $95\%$ & $0.50$ & $0.20$ & $0.08$\\
Fashion-MNIST ($784$) & $26\%$ & $86\%$ & $97\%$ & $0.66$ & $0.23$ & $0.08$\\
CIFAR-10 ($3072$) & $54\%$ & $83\%$ & $94\%$ & $0.46$ & $0.20$ & $0.09$\\
\bottomrule
\end{tabular}
\end{table}

\subsection{What the raw network has to supply}
\label{sec:raw_network}

Let $\rho_v=\mathbb E[v^{\top}J_Fv]$ be the \emph{raw slope}: the average slope of the raw network along $v$ with respect to its own scaled input.
Substituting Theorem~\ref{thm:gain} into Eq.~\eqref{eq:jacobians} gives the raw slope of the optimal network:
\begin{equation}
  \begin{aligned}
  \varepsilon\text{-prediction}:\qquad
  &\rho_v=\frac{s}{\sigma}\,g_v(\varepsilon^\star)\in\Bigl[\frac{s\,\sigma}{\lambda_v+\sigma^2},\ \frac{s}{\sigma}\Bigr],\\
  x_0\text{-prediction}:\qquad
  &\rho_v=s\,\bigl(1-g_v(\varepsilon^\star)\bigr)\in\Bigl[0,\ \frac{s\,\lambda_v}{\lambda_v+\sigma^2}\Bigr].
  \end{aligned}
  \label{eq:raw}
\end{equation}
Let $\sigma_{\min}$ and $\sigma_{\max}$ be the lowest and highest training noise levels.
Along a direction with $\lambda_v\ll\sigma_{\min}^2$, the $\varepsilon$-prediction network needs raw slope $s/\sigma$ at every noise level: about one at high noise and $\sigma_d/\sigma_{\min}$ at $\sigma_{\min}$, which is $20$ for the $\sigma_d=1$ and $\sigma_{\min}=0.05$ of our MNIST experiments.
The same network with $x_0$-prediction needs raw slope zero at every noise level, because the conversion supplies the factor $1/\sigma$ exactly.
For a general input scaling, the $\varepsilon$-prediction requirement reads $\rho_v=g_v(\varepsilon^\star)/(\sigma c_{\mathrm{in}})$.
Targets that mix data and noise have the same requirement at low noise: for $v$-prediction and for the preconditioned target of \citet{karras2022elucidating} (the EDM target), the required raw slope along a low-variance direction has magnitude $\sigma_d/\sigma$ (Appendix~\ref{app:mixtures}).

\subsection{The error of a predictor with a gain deficit}
\label{sec:price}

How much error does a predictor make when its gain falls below the optimal one?
The following bounds hold for any predictor.

\begin{proposition}[Error of a predictor with a gain deficit]
\label{thm:price}
Let $\hat\varepsilon$ be any measurable function of $(x,\sigma)$ with finite second moment, and let $v$ be a unit vector. Then
\begin{equation}
  e_v(\hat\varepsilon)-e_v(\varepsilon^\star)
  =\mathbb E\langle v,\hat\varepsilon-\varepsilon^\star\rangle^2
  \ \ge\ \frac{\bigl(g_v(\varepsilon^\star)-g_v(\hat\varepsilon)\bigr)^2}{g_v(\varepsilon^\star)}
  \ \ge\ \bigl(g_v(\varepsilon^\star)-g_v(\hat\varepsilon)\bigr)^2 ,
  \label{eq:price}
\end{equation}
and
\begin{equation}
  e_v(\hat\varepsilon)
  =\bigl(1-g_v(\hat\varepsilon)\bigr)^2
  +\mathbb E\bigl(\langle v,\hat\varepsilon\rangle-g_v(\hat\varepsilon)\langle v,\varepsilon\rangle\bigr)^2
  \ \ge\ \bigl(1-g_v(\hat\varepsilon)\bigr)^2 .
  \label{eq:price_identity}
\end{equation}
On average over directions, $\operatorname{MSE}(\hat\varepsilon)-\operatorname{MSE}(\varepsilon^\star)\ge(r^\star-r)^2/r^\star$.
\end{proposition}

The proof is in Appendix~\ref{app:proof_price}.
A predictor whose gain along a direction is below the optimal gain thus has an excess error of at least the squared deficit there, whereas the optimal error along a low-variance direction is at most $\lambda_v/\sigma^2$.
By Eq.~\eqref{eq:price_identity}, the bound $(1-g_v)^2$ is attained exactly when the prediction along $v$ is a multiple of the injected noise.
Averaged over a set of directions, the bound reads $e\ge(1-g)^2$ by Jensen's inequality.

\section{Changing the Slope Across Noise Levels}
\label{sec:retuning}

Why might a trained network fall short of the required amplification?
By Eq.~\eqref{eq:raw}, an $\varepsilon$-prediction network must make its raw slope along low-variance directions about $\sigma_d/\sigma_{\min}$ times larger at $\sigma_{\min}$ than at $\sigma_{\max}$.
Its output is then a product of the input and a function of the noise condition, which a ReLU network approximates with depth and size logarithmic in the required accuracy~\citep{yarotsky2017error}.
Proposition~\ref{prop:compromise} gives the gain of a network whose slope is the same at every noise level.
The proof is in Appendix~\ref{app:proofs_retuning}; a result for networks with a narrow layer is stated and tested in Appendix~\ref{app:bottleneck} (Corollary~\ref{cor:bottleneck}).

\begin{proposition}[Gain with a slope shared across noise levels; cf.~\citealp{jin2026understanding}]
\label{prop:compromise}
Suppose that along a direction $v$ with constant data the raw network is affine in its scaled input $u=x/s$, $\langle v,F\rangle=a\,\langle v,u\rangle+b(\sigma)$, with a slope $a$ shared across noise levels and a free offset $b$, and that noise levels are drawn from a distribution $\pi$, which includes any loss weighting and whose support has infimum $\sigma_{\min}>0$.
With $h(\sigma)=\sigma/s$ the gain per unit slope, the $\varepsilon$-loss along $v$ is minimized by
\begin{equation}
  a^\star=\frac{\mathbb E_\pi[h]}{\mathbb E_\pi[h^2]},
  \qquad
  g_v\big|_{\sigma=\sigma_{\min}}=a^\star h(\sigma_{\min})\le1 ,
  \label{eq:compromise}
\end{equation}
with equality if and only if $\pi$ is concentrated on $\sigma_{\min}$.
With $x_0$-prediction the optimal shared slope is zero for every $\pi$, and the gain is one at every noise level.
\end{proposition}

For log-uniform $\pi$ on $[\sigma_{\min},\sigma_{\max}]$ with $\sigma_{\min}=0.05$ and $\sigma_d=1$, this shared-slope gain at $\sigma_{\min}$ is $0.50$, $0.20$, $0.08$, and $0.06$ for range ratios $\sigma_{\max}/\sigma_{\min}$ of $3$, $10$, $60$, and $300$.
Weighting the levels by $\sigma^2$, as the $x_0$-loss does (Section~\ref{sec:related_work}), gives $0.05$ for ratio $300$.
The proposition adds a free offset to the shared-weight solution of \citet{jin2026understanding}.

\section{Experiments}
\label{sec:results}

This section measures whether trained networks attain the required gain (Section~\ref{sec:main_observation}), how much of their error the deficit explains (Section~\ref{sec:price_results}), and how the deficit depends on the loss, the training noise range and length, and the input scaling (Sections~\ref{sec:loss_control}--\ref{sec:input_scaling}).

\subsection{Setup}
\label{sec:experimental_protocol}

\paragraph{Models and training.}
The main experiments use MNIST pixels scaled to $[0,1]$ and a $46.8$-million-parameter ReLU MLP with hidden widths $4096$, $4096$, $4096$, and $2048$, to which the noise condition is concatenated.
Unless stated otherwise, $\log\sigma$ is sampled uniformly over $[\log0.05,\log15]$ with $\sigma_d=1$, each model is trained with the mean-squared error of its own target using Adam at a constant learning rate for $60{,}000$ updates, and three training seeds are used.
This configuration is the default MLP.
A dilated CNN and a U-Net, Fashion-MNIST with the same noise range, and CIFAR-10 with the range $[0.05,50]$ serve as additional configurations, which differ in number of updates, learning rate, and data scale $\sigma_d$ (Table~\ref{tab:training_settings}).

\paragraph{Held-out measurements.}
For each model, we add noise to $10{,}000$ test images, convert the output to a noise prediction, and project the prediction and the injected noise onto the principal directions of the training set.
The gain along a direction is the sample estimate of Eq.~\eqref{eq:gain} (Appendix~\ref{app:implementation}); models on the same dataset share images and noise draws.
We call a principal direction \emph{noise-only} if $\lambda_i\le0.1\,\sigma_{\min}^2$ with $\sigma_{\min}=0.05$, so that its variance is low at every training noise level.
There are $221$ such directions for MNIST, $31$ for Fashion-MNIST, and $896$ for CIFAR-10, and Theorem~\ref{thm:gain} guarantees an optimal gain of at least $0.96$ on average over them.
From here on, $g$ and $e$ are the averages over the noise-only directions.
Appendix~\ref{app:additional_results} adds spectral norms of the Jacobian and a variance-preserving control (Tables~\ref{tab:spectral_norm} and~\ref{tab:vp}).

\subsection{Only some networks attain the required gain with noise prediction}
\label{sec:main_observation}

Table~\ref{tab:main} gives the gain and error along noise-only directions at $\sigma=0.05$.
With $x_0$-prediction, the gain is between $0.99$ and $1.00$ for every model in the table: the conversion supplies the amplification, and a raw network with zero slope already has gain one.
With $\varepsilon$-prediction, it is $0.97$--$0.99$ for the U-Nets, $0.97$ and $0.78$ for the CNN on MNIST and CIFAR-10, and $0.35$ and $0.42$ for the MLP on MNIST and Fashion-MNIST.
The CIFAR-10 $\varepsilon$-prediction MLP has a gain of $0.12$ and barely predicts the noise at any level (MSE about $0.9$).
MLPs trained with $v$-prediction or the EDM target reach $0.50$.

The gap between the MLP and the U-Net on MNIST does not come from their different learning rates or data scales $\sigma_d$ (Table~\ref{tab:controls}).
The U-Net attains a gain of $0.99$ with the learning rate of the MLP and $1.00$ with its $\sigma_d$; the MLP attains at most $0.55$ with either U-Net setting after the default $60{,}000$ updates.

\begin{figure}[t]
  \centering
  \includegraphics[width=\textwidth]{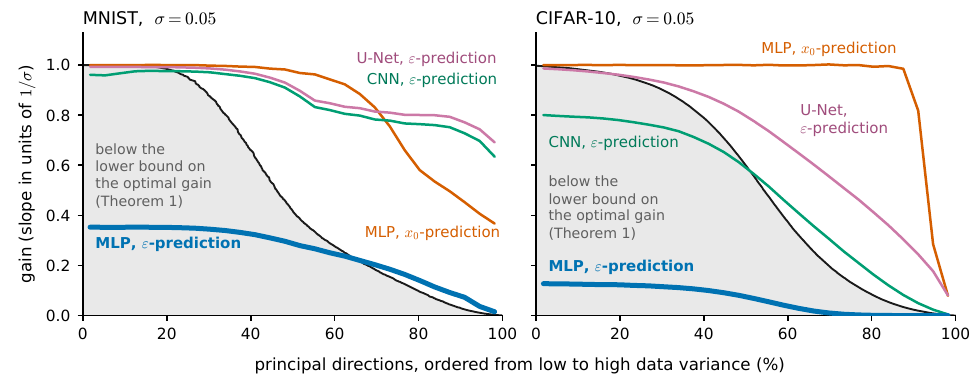}
  \caption{Where the data hardly vary (left of each panel), the $\varepsilon$-prediction MLP has far less gain than any optimal predictor. The U-Nets and the $x_0$-prediction MLPs follow or exceed the bound. Each curve is the gain along the principal directions at $\sigma=0.05$, ordered from low to high data variance. The edge of the shaded region is the lower bound $\sigma^2/(\lambda_i+\sigma^2)$ on the optimal gain (Theorem~\ref{thm:gain}). Curves are means over three training seeds.}
  \label{fig:spectrum}
\end{figure}

Figure~\ref{fig:spectrum} shows the gain along each principal direction.
The $\varepsilon$-prediction MLP lies far below the lower bound of Theorem~\ref{thm:gain} throughout the low-variance half of the directions, whereas the U-Net and the $x_0$-prediction MLP follow or exceed it.

\begin{table}[t]
\centering
\caption{Gain $g$ and error $e$ along noise-only directions at $\sigma=0.05$, the lower bound $(1-g)^2$ of Proposition~\ref{thm:price}, and the per-coordinate noise-prediction MSE over all directions at $\sigma=0.05$. Each model is trained with the loss of its own target over the full noise range; EDM denotes the preconditioned target of \citet{karras2022elucidating} (Appendix~\ref{app:mixtures}). Values are means over three training seeds on held-out images; $\pm$ denotes the sample standard deviation. An MSE above one is worse than predicting zero (Section~\ref{sec:loss_control}).}
\label{tab:main}
\begin{tabular}{lllccccc}
\toprule
Dataset & Architecture & Prediction & $\sigma_d$ & $g$ & $e$ & $(1-g)^2$ & MSE\\
\midrule
MNIST & MLP & $\varepsilon$ & $1$ & $0.352\pm0.002$ & $0.432$ & $0.420$ & $0.670$\\
 & MLP & $x_0$ & $1$ & $1.000\pm0.000$ & $0.044$ & $0.000$ & $1.178$\\
 & MLP & $v$ & $1$ & $0.499\pm0.001$ & $0.264$ & $0.251$ & $0.598$\\
 & MLP & EDM & $1$ & $0.502\pm0.000$ & $0.261$ & $0.248$ & $0.597$\\
 & CNN & $\varepsilon$ & $1$ & $0.971\pm0.005$ & $0.006$ & $0.001$ & $0.117$\\
 & U-Net & $\varepsilon$ & $0.31$ & $0.992\pm0.008$ & $0.001$ & $0.000$ & $0.102$\\
 & U-Net & $x_0$ & $0.31$ & $0.997\pm0.001$ & $0.003$ & $0.000$ & $0.142$\\
\midrule
Fashion-MNIST & MLP & $\varepsilon$ & $1$ & $0.425\pm0.001$ & $0.351$ & $0.331$ & $0.707$\\
 & MLP & $x_0$ & $1$ & $1.000\pm0.000$ & $0.047$ & $0.000$ & $1.407$\\
\midrule
CIFAR-10 & MLP & $\varepsilon$ & $1$ & $0.124\pm0.006$ & $0.849$ & $0.768$ & $0.924$\\
 & MLP & $x_0$ & $1$ & $1.000\pm0.000$ & $0.113$ & $0.000$ & $5.874$\\
 & CNN & $\varepsilon$ & $1$ & $0.785\pm0.028$ & $0.094$ & $0.046$ & $0.451$\\
 & CNN & $x_0$ & $1$ & $1.001\pm0.000$ & $0.063$ & $0.000$ & $1.753$\\
 & U-Net & $\varepsilon$ & $0.5$ & $0.968\pm0.009$ & $0.027$ & $0.001$ & $0.300$\\
 & U-Net & $x_0$ & $0.5$ & $0.994\pm0.001$ & $0.040$ & $0.000$ & $0.476$\\
\bottomrule
\end{tabular}
\end{table}

\subsection{The default MLP's error along noise-only directions is mostly the squared deficit}
\label{sec:price_results}

\begin{figure}[t]
  \centering
  \includegraphics[width=\textwidth]{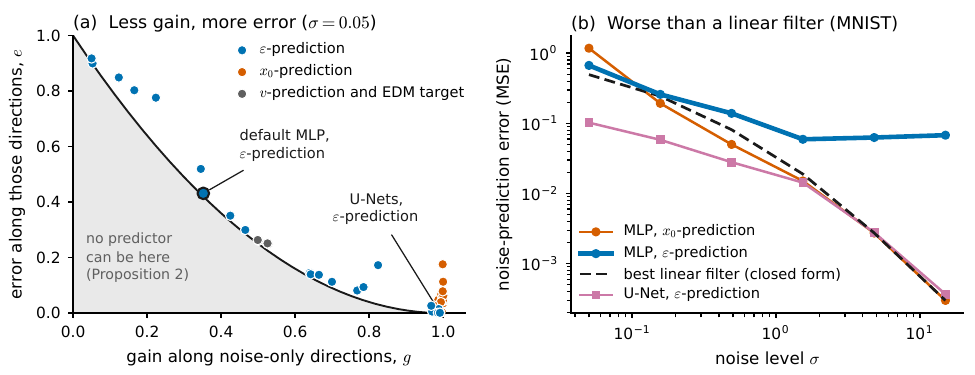}
  \caption{\textbf{(a)} The lower bound on prediction error increases as the gain falls below one. Each point is one trained configuration on one of the three datasets at $\sigma=0.05$. By Eq.~\eqref{eq:price_identity}, no predictor lies in the shaded region, and the height above its edge is the error in excess of the lower bound. \textbf{(b)} On MNIST, the $\varepsilon$-prediction MLP of Table~\ref{tab:main} has a larger noise-prediction error than the best linear filter at every noise level.}
  \label{fig:price}
\end{figure}

Equation~\eqref{eq:price_identity} splits the error along a direction into the squared deficit and a remainder.
For the $\varepsilon$-prediction MLPs on MNIST and Fashion-MNIST, the squared deficit $(1-g)^2$ makes up nearly all of it: $0.420$ of $0.432$ and $0.331$ of $0.351$ (Figure~\ref{fig:price}a).
These directions contribute $0.12$ of the total MSE of $0.670$ on MNIST and $0.01$ of $0.707$ on Fashion-MNIST.
A closed-form linear (Wiener) filter has a lower MSE at $\sigma=0.05$ than the $\varepsilon$-prediction MLPs of Table~\ref{tab:main} on all three datasets ($0.495$, $0.669$, and $0.469$ against $0.670$, $0.707$, and $0.924$; Figure~\ref{fig:price}b for MNIST).

\subsection{Prediction and loss have separate effects}
\label{sec:loss_control}

In Table~\ref{tab:main}, the $x_0$-prediction models have the larger MSE at $\sigma=0.05$.
That comparison changes both the prediction target and the loss, so we train all four combinations of prediction $\{\varepsilon,x_0\}$ and loss $\{\varepsilon,x_0\}$ with the same MLP, noise range, and number of updates (Table~\ref{tab:output_loss}; cf.~\citealp{li2026back,kim2026analyzing}).
With $x_0$-prediction, the gain is $0.996$ and $1.000$ under the two losses.
With $\varepsilon$-prediction, it depends on the loss: $0.352$ under the $\varepsilon$-loss and $0.053$ under the $x_0$-loss, close to the shared-slope gain of Proposition~\ref{prop:compromise} for that weighting ($0.05$).
Under a common $\varepsilon$-loss, $x_0$-prediction has the lower MSE on MNIST ($0.542$ against $0.670$), about the same on Fashion-MNIST, and a larger one for the CIFAR-10 MLP and CNN (Table~\ref{tab:swap}).
With the $x_0$-loss, the $x_0$-prediction MLPs' MSE at $\sigma=0.05$ exceeds one, worse than predicting zero: this loss gives low noise levels almost no weight, and the network barely denoises there.
For the MNIST MLP, the error lies outside the noise-only directions ($1.6$ there against $0.04$ along them).

\begin{table}[b]
\centering
\caption{All four combinations of prediction and loss for the MNIST MLP trained over $\sigma\in[0.05,15]$. Prediction is the network's target; loss is the space in which the MSE is minimized. All values are evaluated at $\sigma=0.05$ and are means over three training seeds.}
\label{tab:output_loss}
\begin{tabular}{ccccc}
\toprule
Prediction & Loss & $g$ & $e$ & MSE \\
\midrule
$\varepsilon$ & $\varepsilon$ & $0.352$ & $0.432$ & $0.670$ \\
$x_0$ & $x_0$ & $1.000$ & $0.044$ & $1.178$ \\
$x_0$ & $\varepsilon$ & $0.996$ & $0.072$ & $0.542$ \\
$\varepsilon$ & $x_0$ & $0.053$ & $0.900$ & $0.964$ \\
\bottomrule
\end{tabular}
\end{table}

\subsection{The gain depends on the training noise range and training length}
\label{sec:range_sweep}

\begin{figure}[t]
  \centering
  \includegraphics[width=\textwidth]{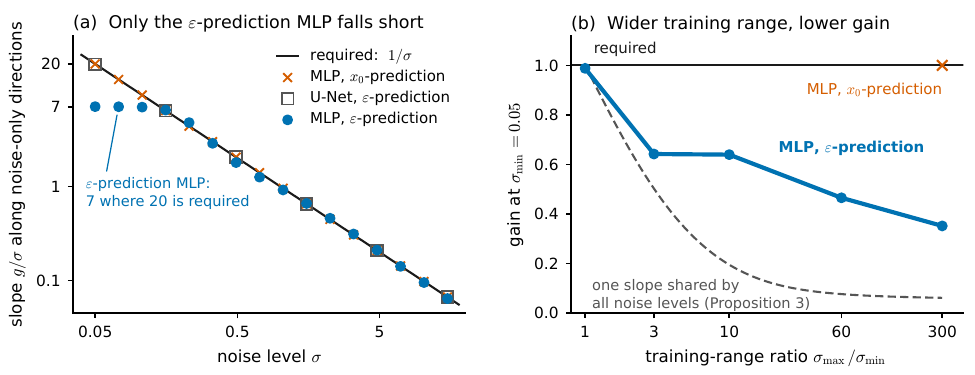}
  \caption{\textbf{(a)} The $\varepsilon$-prediction MLP follows the required slope $1/\sigma$ down to $\sigma\approx0.16$ and stays near $7$ below it. Shown is the slope $g/\sigma$ along the noise-only directions of MNIST at sixteen noise levels (means over three seeds; the U-Net at six levels). \textbf{(b)} The wider the training noise range, the lower the gain of the $\varepsilon$-prediction MLP at $\sigma_{\min}=0.05$; $\sigma_{\min}$ and the number of updates are fixed (three seeds; error bars are smaller than the markers). The dashed curve is the gain of a network with one slope shared by all noise levels (Proposition~\ref{prop:compromise}).}
  \label{fig:retuning}
\end{figure}

With one slope shared by all noise levels, the gain at $\sigma_{\min}$ falls as the training noise range widens (Section~\ref{sec:retuning}).
We test whether the trained MLP adapts its slope better than that.
After $60{,}000$ updates, the slope $g/\sigma$ of the $\varepsilon$-prediction MLP along noise-only directions follows the requirement down to $\sigma\approx0.16$ and stays near $7$ below it, where up to $20$ is required (Figure~\ref{fig:retuning}a).
The U-Net and the $x_0$-prediction MLP follow $1/\sigma$ throughout.

Trained only at $\sigma=0.05$ with the same number of updates, the same MLP attains the required amplification, with nearly the same gain and MSE for both prediction targets: $g=0.988$ and $0.987$, and MSE $0.40$ and $0.41$.
Widening the range ratio to $3$, $10$, $60$, and $300$ at fixed $\sigma_{\min}$ and number of updates lowers the gain of $\varepsilon$-prediction to $0.64$, $0.64$, $0.47$, and $0.35$ (Figure~\ref{fig:retuning}b).
The measured gain lies above the shared-slope gain of Proposition~\ref{prop:compromise} and below the requirement: the network changes its slope across noise levels, by less than is required.

The single-level model reaches a gain of $0.97$ within $18{,}000$ updates.
The default MLP reaches $0.35$ after $60{,}000$ updates; four times as many updates and a tenfold larger learning rate each raise it to about $0.55$.
With both, the gain is $0.72$ after $4$ times the default updates and $0.89$ after $64$ times, a slope of $17.7$ where $20$ is required; the MSE is then $0.225$, below the linear filter's $0.495$.

\subsection{Dividing the input by \texorpdfstring{$\sigma$}{sigma} removes most of the default MLP's deficit}
\label{sec:input_scaling}

With $c_{\mathrm{in}}=1/\sigma$, under which the required raw slope is at most one at every level, the default MLP attains a gain of $0.92$ (Table~\ref{tab:controls}).
A smaller data scale, $\sigma_d=0.31$, lowers the required raw slope from $20$ to $6.3$ and raises the shared-slope gain from $0.06$ to $0.18$, but lowers the measured gain from $0.35$ to $0.25$.

Changes to the network itself raise the gain less.
An MLP with $4.6$ times the parameters reaches a gain of $0.66$.
A learned input skip (Appendix~\ref{app:implementation}), which can represent the required slope exactly, reaches $0.70$, and feature-wise linear modulation (FiLM;~\citealp{perez2018film}) by the noise condition $0.77$.
Without the noise condition and input scaling, the gain drops to $0.16$ with $\varepsilon$-prediction but stays at $1.00$ with $x_0$-prediction.

\section{Discussion}
\label{sec:discussion}

\paragraph{Implications.}
First, every target that still contains the noise at low noise levels, including $v$-prediction and the EDM target, requires a raw slope of order $1/(\sigma c_{\mathrm{in}})$ along a large share of the directions of an image, so the input scaling decides how much amplification the network itself must supply.
The conversion formula moves the factor $1/\sigma$ from the input to the output: a clean-data network need not amplify its input, but its output errors are divided by $\sigma$, as converting a noise prediction to a clean estimate multiplies its output errors by $\sigma$ at high noise~\citep{salimans2022progressive,karras2022elucidating}.
Second, the directional gain can be checked on any trained model with forward passes, and Eq.~\eqref{eq:price_identity} splits the error along a low-variance direction into the part caused by a deficit and the rest.
Third, prediction target and loss are separate choices: clean-data prediction has gain near one under either loss, and the $\varepsilon$-loss gives it lower low-noise error than the $x_0$-loss.

\paragraph{Limitations.}
The bounds state what is required and how much error a deficit causes; they do not predict which networks fall short.
Of the optimizer settings, only the learning rate was varied.
The range sweep fixes the number of updates, so a wider range also leaves fewer updates near $\sigma_{\min}$.
We do not establish a quantitative relation between the gain deficit and sample quality.

\section{Conclusion}
\label{sec:conclusion}

Noise prediction and clean-data prediction require a diffusion network to amplify its input by different amounts.
The optimal noise predictor has a slope close to $1/\sigma$ wherever the data vary much less than the noise.
Clean-data prediction receives it from the output conversion.
Noise prediction must supply it through the network unless the input is divided by the noise level.
The input scaling, together with the prediction target, therefore decides how much a diffusion network must amplify its input.
Predicting from the architecture which networks fall short, and relating the deficit to sample quality, are left for future work.

\vspace{6pt}

\bibliographystyle{tmlr}
\bibliography{references,references_added}

\begin{thebibliography}{50}
\providecommand{\natexlab}[1]{#1}
\providecommand{\url}[1]{\texttt{#1}}
\expandafter\ifx\csname urlstyle\endcsname\relax
  \providecommand{\doi}[1]{doi: #1}\else
  \providecommand{\doi}{doi: \begingroup \urlstyle{rm}\Url}\fi

\bibitem[Aishima \& Ikeda(2026)Aishima and Ikeda]{aishima2026theoretical}
Yuta Aishima and Kazushi Ikeda.
\newblock Theoretical analysis of the denoising autoencoder using {T}weedie's formula.
\newblock \emph{Neural Networks}, 204:\penalty0 109287, 2026.
\newblock \doi{10.1016/j.neunet.2026.109287}.

\bibitem[Chen et~al.(2023)Chen, Huang, Zhao, and Wang]{chen2023score}
Minshuo Chen, Kaixuan Huang, Tuo Zhao, and Mengdi Wang.
\newblock Score approximation, estimation and distribution recovery of diffusion models on low-dimensional data.
\newblock In \emph{Proceedings of the 40th International Conference on Machine Learning}, volume 202 of \emph{Proceedings of Machine Learning Research}, pp.\  4672--4712, 2023.

\bibitem[Dhariwal \& Nichol(2021)Dhariwal and Nichol]{dhariwal2021diffusion}
Prafulla Dhariwal and Alexander Nichol.
\newblock Diffusion models beat {GANs} on image synthesis.
\newblock In \emph{Advances in Neural Information Processing Systems}, volume~34, 2021.
\newblock URL \url{https://proceedings.neurips.cc/paper/2021/hash/49ad23d1ec9fa4bd8d77d02681df5cfa-Abstract.html}.

\bibitem[Efron(2004)]{efron2004estimation}
Bradley Efron.
\newblock The estimation of prediction error: Covariance penalties and cross-validation.
\newblock \emph{Journal of the American Statistical Association}, 99\penalty0 (467):\penalty0 619--632, 2004.
\newblock \doi{10.1198/016214504000000692}.

\bibitem[Efron(2011)]{efron2011tweedie}
Bradley Efron.
\newblock Tweedie's formula and selection bias.
\newblock \emph{Journal of the American Statistical Association}, 106\penalty0 (496):\penalty0 1602--1614, 2011.
\newblock \doi{10.1198/jasa.2011.tm11181}.

\bibitem[Elfwing et~al.(2018)Elfwing, Uchibe, and Doya]{elfwing2018sigmoid}
Stefan Elfwing, Eiji Uchibe, and Kenji Doya.
\newblock Sigmoid-weighted linear units for neural network function approximation in reinforcement learning.
\newblock \emph{Neural Networks}, 107:\penalty0 3--11, 2018.
\newblock \doi{10.1016/j.neunet.2017.12.012}.

\bibitem[Fu et~al.(2026)Fu, Wang, Zhou, Cen, and Zhu]{fu2026equivalent}
Funing Fu, Tenghui Wang, Guanyu Zhou, Junyong Cen, and Qichao Zhu.
\newblock Equivalent flows, unequal learning: Clean-latent prediction in transformers.
\newblock \emph{arXiv preprint arXiv:2605.27102}, 2026.
\newblock \doi{10.48550/arXiv.2605.27102}.

\bibitem[Gagneux et~al.(2025)Gagneux, Martin, Gribonval, and Massias]{gagneux2025generation}
Anne Gagneux, S{\'e}gol{\`e}ne Martin, R{\'e}mi Gribonval, and Mathurin Massias.
\newblock The generation phases of flow matching: A denoising perspective.
\newblock \emph{arXiv preprint arXiv:2510.24830}, 2025.
\newblock \doi{10.48550/arXiv.2510.24830}.
\newblock URL \url{https://arxiv.org/abs/2510.24830}.

\bibitem[Gagneux et~al.(2026)Gagneux, Martin, Gribonval, and Massias]{gagneux2026training}
Anne Gagneux, S{\'e}gol{\`e}ne Martin, R{\'e}mi Gribonval, and Mathurin Massias.
\newblock Training flow matching: The role of weighting and parameterization.
\newblock \emph{arXiv preprint arXiv:2603.06454}, 2026.
\newblock \doi{10.48550/arXiv.2603.06454}.
\newblock URL \url{https://arxiv.org/abs/2603.06454}.
\newblock Presented at the 2nd DeLTa Workshop, ICLR 2026.

\bibitem[Graikos et~al.(2026)Graikos, Jojic, and Samaras]{graikos2026spectral}
Alexandros Graikos, Nebojsa Jojic, and Dimitris Samaras.
\newblock On the spectral properties of generative denoiser {J}acobians.
\newblock \emph{arXiv preprint arXiv:2609.36210}, 2026.
\newblock \doi{10.48550/arXiv.2609.36210}.

\bibitem[Guo et~al.(2011)Guo, Wu, Shamai, and Verd{\'u}]{guo2011estimation}
Dongning Guo, Yihong Wu, Shlomo Shamai, and Sergio Verd{\'u}.
\newblock Estimation in {G}aussian noise: Properties of the minimum mean-square error.
\newblock \emph{IEEE Transactions on Information Theory}, 57\penalty0 (4):\penalty0 2371--2385, 2011.
\newblock \doi{10.1109/TIT.2011.2111010}.

\bibitem[Hang et~al.(2023)Hang, Gu, Li, Bao, Chen, Hu, Geng, and Guo]{hang2023efficient}
Tiankai Hang, Shuyang Gu, Chen Li, Jianmin Bao, Dong Chen, Han Hu, Xin Geng, and Baining Guo.
\newblock Efficient diffusion training via {Min-SNR} weighting strategy.
\newblock In \emph{Proceedings of the IEEE/CVF International Conference on Computer Vision}, pp.\  7407--7417, 2023.
\newblock \doi{10.1109/ICCV51070.2023.00684}.
\newblock URL \url{https://arxiv.org/abs/2303.09556}.

\bibitem[Ho et~al.(2020)Ho, Jain, and Abbeel]{ho2020denoising}
Jonathan Ho, Ajay Jain, and Pieter Abbeel.
\newblock Denoising diffusion probabilistic models.
\newblock In \emph{Advances in Neural Information Processing Systems}, volume~33, 2020.
\newblock URL \url{https://arxiv.org/abs/2006.11239}.

\bibitem[Hoogeboom et~al.(2023)Hoogeboom, Heek, and Salimans]{hoogeboom2023simple}
Emiel Hoogeboom, Jonathan Heek, and Tim Salimans.
\newblock Simple diffusion: End-to-end diffusion for high resolution images.
\newblock In \emph{Proceedings of the 40th International Conference on Machine Learning}, volume 202 of \emph{Proceedings of Machine Learning Research}, pp.\  13213--13232, 2023.
\newblock URL \url{https://proceedings.mlr.press/v202/hoogeboom23a.html}.

\bibitem[Jin \& Wang(2026)Jin and Wang]{jin2026understanding}
Qing Jin and Chaoyang Wang.
\newblock Understanding and learning prediction targets in diffusion models.
\newblock In \emph{Advances in Neural Information Processing Systems}, 2026.

\bibitem[Kadkhodaie et~al.(2024)Kadkhodaie, Guth, Simoncelli, and Mallat]{kadkhodaie2024generalization}
Zahra Kadkhodaie, Florentin Guth, Eero~P. Simoncelli, and St{\'e}phane Mallat.
\newblock Generalization in diffusion models arises from geometry-adaptive harmonic representations.
\newblock In \emph{International Conference on Learning Representations}, 2024.
\newblock URL \url{https://proceedings.iclr.cc/paper_files/paper/2024/file/cbaf319a4712385b5ba8a414808b5713-Paper-Conference.pdf}.

\bibitem[Kang et~al.(2026)Kang, Liu, Qian, and Cheng]{kang2026burden}
Gyeonghun Kang, Pengxi Liu, Bingshuo Qian, and Xiang Cheng.
\newblock The noise-transmission burden of diffusion network: Why image prediction can outperform noise prediction.
\newblock \emph{arXiv preprint arXiv:2610.34834}, 2026.
\newblock \doi{10.48550/arXiv.2610.34834}.

\bibitem[Karras et~al.(2022)Karras, Aittala, Aila, and Laine]{karras2022elucidating}
Tero Karras, Miika Aittala, Timo Aila, and Samuli Laine.
\newblock Elucidating the design space of diffusion-based generative models.
\newblock In \emph{Advances in Neural Information Processing Systems}, volume~35, 2022.
\newblock URL \url{https://arxiv.org/abs/2206.00364}.

\bibitem[Kim(2026)]{kim2026analyzing}
Dongwoo Kim.
\newblock Analyzing learning-dynamics across loss and prediction choices for diffusion models.
\newblock In \emph{Advances in Neural Information Processing Systems}, 2026.

\bibitem[Kingma \& Ba(2015)Kingma and Ba]{kingma2015adam}
Diederik~P. Kingma and Jimmy Ba.
\newblock Adam: A method for stochastic optimization.
\newblock In \emph{International Conference on Learning Representations}, 2015.

\bibitem[Kingma \& Gao(2023)Kingma and Gao]{kingma2023understanding}
Diederik~P. Kingma and Ruiqi Gao.
\newblock Understanding diffusion objectives as the {ELBO} with simple data augmentation.
\newblock In \emph{Advances in Neural Information Processing Systems}, volume~36, 2023.

\bibitem[Kingma et~al.(2021)Kingma, Salimans, Poole, and Ho]{kingma2021variational}
Diederik~P. Kingma, Tim Salimans, Ben Poole, and Jonathan Ho.
\newblock Variational diffusion models.
\newblock In \emph{Advances in Neural Information Processing Systems}, volume~34, 2021.
\newblock URL \url{https://arxiv.org/abs/2107.00630}.

\bibitem[Krizhevsky(2009)]{krizhevsky2009learning}
Alex Krizhevsky.
\newblock Learning multiple layers of features from tiny images.
\newblock Technical report, University of Toronto, 2009.
\newblock URL \url{https://www.cs.toronto.edu/~kriz/learning-features-2009-TR.pdf}.

\bibitem[LeCun et~al.(1998)LeCun, Bottou, Bengio, and Haffner]{lecun1998gradient}
Yann LeCun, L{\'e}on Bottou, Yoshua Bengio, and Patrick Haffner.
\newblock Gradient-based learning applied to document recognition.
\newblock \emph{Proceedings of the IEEE}, 86\penalty0 (11):\penalty0 2278--2324, 1998.
\newblock \doi{10.1109/5.726791}.

\bibitem[Lee \& Lee(2026)Lee and Lee]{lee2026notall}
Yunsung Lee and Hyeongmin Lee.
\newblock Not all prediction targets keep training-free diffusion guidance on the manifold.
\newblock In \emph{European Conference on Computer Vision}, pp.\  399--416. Springer, 2026.
\newblock \doi{10.1007/978-3-032-37232-1_22}.
\newblock URL \url{https://doi.org/10.1007/978-3-032-37232-1_22}.

\bibitem[Li \& He(2026)Li and He]{li2026back}
Tianhong Li and Kaiming He.
\newblock Back to basics: Let denoising generative models denoise.
\newblock In \emph{Proceedings of the IEEE/CVF Conference on Computer Vision and Pattern Recognition}, pp.\  35866--35876, 2026.
\newblock \doi{10.1109/CVPR54509.2026.03370}.
\newblock URL \url{https://openaccess.thecvf.com/content/CVPR2026/html/Li_Back_to_Basics_Let_Denoising_Generative_Models_Denoise_CVPR_2026_paper.html}.

\bibitem[Li et~al.(2024)Li, Dai, and Qu]{li2024understanding}
Xiang Li, Yixiang Dai, and Qing Qu.
\newblock Understanding generalizability of diffusion models requires rethinking the hidden {G}aussian structure.
\newblock In \emph{Advances in Neural Information Processing Systems}, volume~37, 2024.

\bibitem[Liang et~al.(2026)Liang, Kou, Xi, Singh, Zhou, Deng, Cloninger, Wang, and Parhi]{liang2026residual}
Tongtong Liang, Siqi Kou, Ziqiao Xi, Esha Singh, Kun Zhou, Zhijie Deng, Alexander Cloninger, Yu-Xiang Wang, and Rahul Parhi.
\newblock Residual-stream burden shapes representation learning in diffusion transformers.
\newblock \emph{arXiv preprint arXiv:2609.33895}, 2026.
\newblock \doi{10.48550/arXiv.2609.33895}.

\bibitem[Lu et~al.(2025)Lu, Wang, and Bal]{lu2023mathematical}
Yubin Lu, Zhongjian Wang, and Guillaume Bal.
\newblock Mathematical analysis of singularities in the diffusion model under the submanifold assumption.
\newblock \emph{East Asian Journal on Applied Mathematics}, 15\penalty0 (4):\penalty0 669--700, 2025.
\newblock \doi{10.4208/eajam.2024-158.280924}.

\bibitem[Luo et~al.(2026)Luo, Huang, and Yao]{luo2026kills}
Tianze Luo, Haofeng Huang, and Yuan Yao.
\newblock What kills $v$-prediction? {A} patch-wise {PCA} perspective on pixel-space flow matching.
\newblock In \emph{Advances in Neural Information Processing Systems}, 2026.

\bibitem[Manor \& Michaeli(2024)Manor and Michaeli]{manor2024posterior}
Hila Manor and Tomer Michaeli.
\newblock On the posterior distribution in denoising: Application to uncertainty quantification.
\newblock In \emph{International Conference on Learning Representations}, 2024.

\bibitem[Martin et~al.(2026)Martin, Gagneux, Bertrand, Emonet, and Massias]{martin2026beyond}
S{\'e}gol{\`e}ne Martin, Anne Gagneux, Quentin Bertrand, R{\'e}mi Emonet, and Mathurin Massias.
\newblock Beyond the manifold hypothesis: Hybrid spectral parameterizations for flow matching.
\newblock \emph{arXiv preprint arXiv:2609.32432}, 2026.
\newblock \doi{10.48550/arXiv.2609.32432}.

\bibitem[Mohan et~al.(2020)Mohan, Kadkhodaie, Simoncelli, and Fernandez-Granda]{mohan2020robust}
Sreyas Mohan, Zahra Kadkhodaie, Eero~P. Simoncelli, and Carlos Fernandez-Granda.
\newblock Robust and interpretable blind image denoising via bias-free convolutional neural networks.
\newblock In \emph{International Conference on Learning Representations}, 2020.
\newblock URL \url{https://arxiv.org/abs/1906.05478}.

\bibitem[Perez et~al.(2018)Perez, Strub, de~Vries, Dumoulin, and Courville]{perez2018film}
Ethan Perez, Florian Strub, Harm de~Vries, Vincent Dumoulin, and Aaron Courville.
\newblock {FiLM}: Visual reasoning with a general conditioning layer.
\newblock In \emph{Proceedings of the AAAI Conference on Artificial Intelligence}, 2018.
\newblock \doi{10.1609/aaai.v32i1.11671}.

\bibitem[Ramani et~al.(2008)Ramani, Blu, and Unser]{ramani2008monte}
Sathish Ramani, Thierry Blu, and Michael Unser.
\newblock {Monte-Carlo SURE}: A black-box optimization of regularization parameters for general denoising algorithms.
\newblock \emph{IEEE Transactions on Image Processing}, 17\penalty0 (9):\penalty0 1540--1554, 2008.
\newblock \doi{10.1109/TIP.2008.2001404}.

\bibitem[Robbins(1956)]{robbins1956empirical}
Herbert Robbins.
\newblock An empirical {B}ayes approach to statistics.
\newblock In \emph{Proceedings of the Third Berkeley Symposium on Mathematical Statistics and Probability, Volume 1: Contributions to the Theory of Statistics}, pp.\  157--164. University of California Press, 1956.
\newblock \doi{10.1525/9780520313880-015}.

\bibitem[Ronneberger et~al.(2015)Ronneberger, Fischer, and Brox]{ronneberger2015unet}
Olaf Ronneberger, Philipp Fischer, and Thomas Brox.
\newblock {U-Net}: Convolutional networks for biomedical image segmentation.
\newblock In \emph{Medical Image Computing and Computer-Assisted Intervention}, pp.\  234--241, 2015.
\newblock \doi{10.1007/978-3-319-24574-4_28}.
\newblock URL \url{https://arxiv.org/abs/1505.04597}.

\bibitem[Salimans \& Ho(2022)Salimans and Ho]{salimans2022progressive}
Tim Salimans and Jonathan Ho.
\newblock Progressive distillation for fast sampling of diffusion models.
\newblock In \emph{International Conference on Learning Representations}, 2022.
\newblock URL \url{https://arxiv.org/abs/2202.00512}.

\bibitem[Sohl-Dickstein et~al.(2015)Sohl-Dickstein, Weiss, Maheswaranathan, and Ganguli]{sohlDickstein2015deep}
Jascha Sohl-Dickstein, Eric~A. Weiss, Niru Maheswaranathan, and Surya Ganguli.
\newblock Deep unsupervised learning using nonequilibrium thermodynamics.
\newblock In \emph{Proceedings of the 32nd International Conference on Machine Learning}, volume~37 of \emph{Proceedings of Machine Learning Research}, pp.\  2256--2265, 2015.
\newblock URL \url{https://proceedings.mlr.press/v37/sohl-dickstein15.html}.

\bibitem[Song \& Ermon(2019)Song and Ermon]{song2019generative}
Yang Song and Stefano Ermon.
\newblock Generative modeling by estimating gradients of the data distribution.
\newblock In \emph{Advances in Neural Information Processing Systems}, volume~32, 2019.
\newblock URL \url{https://arxiv.org/abs/1907.05600}.

\bibitem[Song \& Ermon(2020)Song and Ermon]{song2020improved}
Yang Song and Stefano Ermon.
\newblock Improved techniques for training score-based generative models.
\newblock In \emph{Advances in Neural Information Processing Systems}, volume~33, 2020.
\newblock URL \url{https://arxiv.org/abs/2006.09011}.

\bibitem[Song et~al.(2021)Song, Sohl-Dickstein, Kingma, Kumar, Ermon, and Poole]{song2021score}
Yang Song, Jascha Sohl-Dickstein, Diederik~P. Kingma, Abhishek Kumar, Stefano Ermon, and Ben Poole.
\newblock Score-based generative modeling through stochastic differential equations.
\newblock In \emph{International Conference on Learning Representations}, 2021.
\newblock URL \url{https://arxiv.org/abs/2011.13456}.

\bibitem[Stein(1981)]{stein1981estimation}
Charles~M. Stein.
\newblock Estimation of the mean of a multivariate normal distribution.
\newblock \emph{The Annals of Statistics}, 9\penalty0 (6):\penalty0 1135--1151, 1981.
\newblock \doi{10.1214/aos/1176345632}.

\bibitem[Wang \& Pehlevan(2025)Wang and Pehlevan]{wang2025analytical}
Binxu Wang and Cengiz Pehlevan.
\newblock An analytical theory of spectral bias in the learning dynamics of diffusion models.
\newblock In \emph{Advances in Neural Information Processing Systems}, volume~38, 2025.

\bibitem[Xiao et~al.(2017)Xiao, Rasul, and Vollgraf]{xiao2017fashion}
Han Xiao, Kashif Rasul, and Roland Vollgraf.
\newblock {Fashion-MNIST}: A novel image dataset for benchmarking machine learning algorithms.
\newblock \emph{arXiv preprint arXiv:1708.07747}, 2017.
\newblock \doi{10.48550/arXiv.1708.07747}.
\newblock URL \url{https://arxiv.org/abs/1708.07747}.

\bibitem[Yang et~al.(2024)Yang, Feng, Zhang, Shen, Zhu, Huang, Zhang, Liu, Zhao, Zhou, and Cheng]{yang2024lipschitz}
Zhantao Yang, Ruili Feng, Han Zhang, Yujun Shen, Kai Zhu, Lianghua Huang, Yifei Zhang, Yu~Liu, Deli Zhao, Jingren Zhou, and Fan Cheng.
\newblock Lipschitz singularities in diffusion models.
\newblock In \emph{International Conference on Learning Representations}, 2024.
\newblock URL \url{https://arxiv.org/abs/2306.11251}.

\bibitem[Yarotsky(2017)]{yarotsky2017error}
Dmitry Yarotsky.
\newblock Error bounds for approximations with deep {ReLU} networks.
\newblock \emph{Neural Networks}, 94:\penalty0 103--114, 2017.
\newblock \doi{10.1016/j.neunet.2017.07.002}.

\bibitem[Zeng \& Yan(2025)Zeng and Yan]{zeng2025flow}
Weili Zeng and Yichao Yan.
\newblock Flow matching in the low-noise regime: Pathologies and a contrastive remedy.
\newblock \emph{arXiv preprint arXiv:2509.20952}, 2025.
\newblock \doi{10.48550/arXiv.2509.20952}.
\newblock URL \url{https://arxiv.org/abs/2509.20952}.

\bibitem[Zeng et~al.(2026)Zeng, Xiang, Zhang, and Lu]{zeng2026dsadiff}
Xianhua Zeng, Yixin Xiang, Jian Zhang, and Bowen Lu.
\newblock {DSA-Diff}: Dynamic schedule alignment for training-inference consistent modality translation in x-prediction diffusion model.
\newblock \emph{Neural Networks}, 198:\penalty0 108611, 2026.
\newblock \doi{10.1016/j.neunet.2026.108611}.

\bibitem[Zheng et~al.(2026)Zheng, Ma, Tong, and Xie]{zheng2025diffusion}
Boyang Zheng, Nanye Ma, Shengbang Tong, and Saining Xie.
\newblock Diffusion transformers with representation autoencoders.
\newblock In \emph{International Conference on Learning Representations}, 2026.

\end{thebibliography}

\clearpage
\appendix
\raggedbottom

\section{Proofs}
\label{app:proofs}

\subsection{Proof of Theorem~\ref{thm:gain}}
\label{app:proof_gain}

Because $\varepsilon^\star=\mathbb E[\varepsilon\mid x]$, the tower property gives
$g_v(\varepsilon^\star)=\mathbb E\langle v,\varepsilon^\star\rangle^2\ge0$ and
$e_v(\varepsilon^\star)=\mathbb E\langle v,\varepsilon\rangle^2-\mathbb E\langle v,\varepsilon^\star\rangle^2=1-g_v(\varepsilon^\star)$, so $g_v(\varepsilon^\star)\le1$.
Since $\langle v,\varepsilon\rangle=(\langle v,x\rangle-\langle v,x_0\rangle)/\sigma$, the error $e_v(\varepsilon^\star)$ equals $\sigma^{-2}$ times the minimum mean-squared error of estimating $\langle v,x_0\rangle$ from $x$.
This is at most the error of the best linear estimate from the scalar $\langle v,x\rangle=\langle v,x_0\rangle+\sigma\langle v,\varepsilon\rangle$, which is $\lambda_v\sigma^2/(\lambda_v+\sigma^2)$~\citep{guo2011estimation}.
Hence $e_v(\varepsilon^\star)\le\lambda_v/(\lambda_v+\sigma^2)$ and $g_v(\varepsilon^\star)\ge\sigma^2/(\lambda_v+\sigma^2)$.
The statement for $m$ follows from $J_{\varepsilon^\star}=(I-J_m)/\sigma$ and Eq.~\eqref{eq:gain}, which give $\mathbb E[v^\top J_mv]=1-g_v(\varepsilon^\star)$, and from $v^{\top}J_mv=\operatorname{Var}(\langle v,x_0\rangle\mid x)/\sigma^2\ge0$ at every $x$ by Eq.~\eqref{eq:bayes_response_covariance}.
For a variance-preserving perturbation $x=\alpha x_0+\sigma\varepsilon$, the same argument applies to $\alpha x_0$, whose variance along $v$ is $\alpha^2\lambda_v$; since $J_{\varepsilon^\star}=(I-\alpha J_m)/\sigma$, the bound on $m$ becomes $0\le\mathbb E[v^\top J_mv]\le\alpha\lambda_v/(\alpha^2\lambda_v+\sigma^2)$.
\qed

\subsection{Proof of Proposition~\ref{thm:price}}
\label{app:proof_price}

The difference $\hat\varepsilon-\varepsilon^\star$ is a function of $x$ and $\mathbb E[\varepsilon^\star-\varepsilon\mid x]=0$, which gives the equality in Eq.~\eqref{eq:price}.
By the tower property and the Cauchy--Schwarz inequality,
$g_v(\hat\varepsilon)-g_v(\varepsilon^\star)=\mathbb E[\langle v,\hat\varepsilon-\varepsilon^\star\rangle\langle v,\varepsilon^\star\rangle]$ has absolute value at most
$(\mathbb E\langle v,\hat\varepsilon-\varepsilon^\star\rangle^2)^{1/2}\,g_v(\varepsilon^\star)^{1/2}$, which is the first inequality; the second uses $0<g_v(\varepsilon^\star)\le1$ from Theorem~\ref{thm:gain}.
The same argument applied to the full vectors gives the averaged form.
For Eq.~\eqref{eq:price_identity}, write $a=\langle v,\hat\varepsilon\rangle$ and $b=\langle v,\varepsilon\rangle$, so that $\mathbb Eb^2=1$ and $g=\mathbb E[ab]$.
Then $\mathbb E(a-b)^2=\mathbb Ea^2-2g+1$ and $(1-g)^2+\mathbb E(a-gb)^2=1-2g+g^2+\mathbb Ea^2-2g^2+g^2$, which coincide.
\qed

\subsection{Proof of Proposition~\ref{prop:compromise}}
\label{app:proofs_retuning}

Along such a direction, $\langle v,x_0\rangle=\gamma$ is constant and $\langle v,x\rangle=\gamma+\sigma\langle v,\varepsilon\rangle$, so a network with slope $a$ predicts $a\,h\,\langle v,\varepsilon\rangle$ plus a term that the offset cancels, and the loss along $v$ is $\mathbb E_\pi[(a\,h(\sigma)-1)^2]$, minimized by $a^\star$.
Since $h$ is increasing, $h^2\ge h(\sigma_{\min})\,h$ on the support of $\pi$, which gives $a^\star h(\sigma_{\min})\le1$ with equality only if $\pi$ is concentrated on $\sigma_{\min}$.
For $x_0$-prediction the target along $v$ is the constant $\gamma$, which slope zero and the offset reproduce exactly.
\qed

\subsection{Noise prediction through a bottleneck}
\label{app:bottleneck}

\begin{corollary}[Noise prediction through a bottleneck]
\label{cor:bottleneck}
Suppose that the Jacobian of a noise predictor has rank at most $w$ at every input, as when the network contains a layer of width $w$ with no path around it.
With $S(\sigma)$ the mean spectral norm of $J_{\hat\varepsilon}$, $r(\sigma)\le(w/d)\,\sigma S(\sigma)$ and
\begin{equation}
  \operatorname{MSE}(\hat\varepsilon)-\operatorname{MSE}(\varepsilon^\star)\ \ge\ \frac{\bigl(r^\star-\tfrac{w}{d}\,\sigma S\bigr)_+^2}{r^\star},
  \qquad r^\star\ge1-\frac{d_{\mathrm{eff}}(\sigma)}{d}.
  \label{eq:bottleneck}
\end{equation}
Here $(t)_+=\max(t,0)$.
With $x_0$-prediction only the clean-data prediction passes through the bottleneck: the Jacobian of the converted noise prediction has rank at least $d-w$, and the optimal clean-data predictor has $\mathbb E\operatorname{tr}J_m\le d_{\mathrm{eff}}(\sigma)$.
\end{corollary}

An $\varepsilon$-prediction network with $\sigma S$ of order one therefore needs a width of at least about $d-d_{\mathrm{eff}}(\sigma)$, whereas the bound places no such requirement on an $x_0$-prediction network.
This Jacobian-based statement complements the bottleneck and width results of \citet{kang2026burden}, \citet{kim2026analyzing}, and \citet{zheng2025diffusion}, and it is consistent with the bottleneck experiments of \citet{li2026back}.

\paragraph{Proof.}
The trace of a matrix is at most its rank times its spectral norm, so $r=(\sigma/d)\,\mathbb E\operatorname{tr}J_{\hat\varepsilon}\le(w/d)\,\sigma S$; the error bound is Proposition~\ref{thm:price}: $(r^\star-r)^2/r^\star$ is non-increasing in $r$ for $r\le r^\star$, so $r$ may be replaced by its upper bound $(w/d)\,\sigma S$ when this is below $r^\star$, and the bound is zero otherwise. The lower bound on $r^\star$ is Eq.~\eqref{eq:deff}. The Jacobian of the converted prediction, $(I-c_{\mathrm{in}}J_F)/\sigma$, differs from $I/\sigma$ by a matrix of rank at most $w$.
\qed

\paragraph{Measurement.}
Setting the width of one hidden layer to $w$ caps the rank of the Jacobian (Corollary~\ref{cor:bottleneck}).
Trained at the single level $\sigma=0.05$, where the unconstrained MLP reaches a projection coefficient $r=0.60$, the bottlenecked $\varepsilon$-prediction MLPs reach $r=0.064$ for $w=64$ and $0.256$ for $w=256$, against the bounds $(w/d)\,\sigma S=0.087$ and $0.345$; trained over the full range, they reach $0.060$ and $0.163$ against $0.066$ and $0.186$.
With $x_0$-prediction, the gain along noise-only directions stays at $1.00$ for both widths (one seed for all bottleneck runs).

\section{Targets That Mix Data and Noise}
\label{app:mixtures}

Suppose that the noise prediction is obtained from the network output by $\hat\varepsilon=A(\sigma)\,x+C(\sigma)\,f_\theta$ with $f_\theta(x,\sigma)=F_\theta(x/s,c_{\mathrm{noise}})$.
Then $g_v(\hat\varepsilon)=\sigma\,(A+C\rho_v/s)$, and the optimal raw network has
\begin{equation}
  \rho_v=\frac{s}{C}\Bigl(\frac{g_v(\varepsilon^\star)}{\sigma}-A\Bigr).
  \label{eq:mixture_slope}
\end{equation}
Noise prediction is $A=0$, $C=1$, and clean-data prediction is $A=1/\sigma$, $C=-1/\sigma$.
The preconditioned output of \citet{karras2022elucidating}, $\hat x_0=c_{\mathrm{skip}}x+c_{\mathrm{out}}f_\theta$ with $c_{\mathrm{skip}}=\sigma_d^2/s^2$ and $c_{\mathrm{out}}=\sigma\sigma_d/s$, has $A=\sigma/s^2$ and $C=-\sigma_d/s$, so that
$\rho_v=-(s^2g_v(\varepsilon^\star)-\sigma^2)/(\sigma\sigma_d)$: zero along a direction of variance $\sigma_d^2$ for which the linear estimate is optimal, and $-\sigma_d/\sigma$ along a low-variance direction.
The variance-exploding form of $v$-prediction, $\hat\varepsilon=(\sigma/s^2)x+(\sigma_d/s)f_\theta$, requires the same magnitude with the opposite sign, so the two targets differ only by the sign of the raw output.
A fixed mixture target $\kappa x_0-(1-\kappa)\varepsilon$ requires $-(1-\kappa)\,s/\sigma$ along a low-variance direction for every $\kappa<1$.
Related direction-wise decompositions for Gaussian data are given by \citet{martin2026beyond}, and \citet{kang2026burden} analyze the effect of preconditioning on their bottleneck floor.

\section{Architectures, Optimization, and Evaluation}
\label{app:implementation}

MNIST~\citep{lecun1998gradient} and Fashion-MNIST~\citep{xiao2017fashion} use $28\times28$ grayscale images scaled to $[0,1]$ ($d=784$), and CIFAR-10~\citep{krizhevsky2009learning} uses $32\times32$ RGB images scaled to $[-1,1]$ ($d=3072$).
The MLP has four ReLU hidden layers of widths $4096$, $4096$, $4096$, and $2048$ without normalization, and the scalar noise condition is concatenated to the scaled image input.
For CIFAR-10, the last hidden layer is narrower than the image, so the MSE of the $\varepsilon$-prediction MLP is at least $1/3$ at every noise level.
The CNN has eight hidden $3\times3$ convolutional layers with $64$ channels and dilations $(1,2,4,8,1,2,4,8)$, without resampling or skip connections, and receives the noise condition as a constant channel.
The U-Net follows a three-resolution encoder--decoder design~\citep{ronneberger2015unet,dhariwal2021diffusion} with channel counts $(32,64,128)$, residual blocks, GroupNorm, SiLU~\citep{elfwing2018sigmoid}, Fourier noise embeddings, and feature-wise linear modulation, without attention.
All runs use Adam~\citep{kingma2015adam} with batch size $200$ and no exponential moving average; checkpoints are evaluated at prespecified epochs (Table~\ref{tab:training_settings}).
The width control uses hidden widths $(8192,8192,8192,8192)$, giving $4.6$ times the parameters; the bottleneck control sets the width of the second hidden layer to $w$.
Of the three conditioning controls, the first replaces concatenation by FiLM~\citep{perez2018film} of every hidden layer, computed from $128$ Gaussian Fourier features of the condition.
The second, the learned input skip, adds to the output the network input times a learned scalar function of the condition.
Both start at zero.
The third removes the noise condition and the input scaling.

\begin{table}[H]
\centering
\caption{Principal training configurations. Parameter counts are approximate; updates are optimizer steps at the evaluated checkpoint.}
\label{tab:training_settings}
\begin{tabular}{llrclrr}
\toprule
Dataset & Model & Params. & $\sigma_d$ & Learning rate & Epochs & Updates \\
\midrule
MNIST & MLP & $46.8$M & $1$ & $2\times10^{-5}$ & $200$ & $60{,}000$ \\
MNIST & CNN & $0.26$M & $1$ & $2\times10^{-4}$ & $120$ & $36{,}000$ \\
MNIST & U-Net & $3.15$M & $0.31$ & $2\times10^{-4}$ & $120$ & $36{,}000$ \\
\midrule
Fashion-MNIST & MLP & $46.8$M & $1$ & $2\times10^{-5}$ & $600$ & $180{,}000$ \\
\midrule
CIFAR-10 & MLP & $60.8$M & $1$ & $2\times10^{-5}$ & $600$ & $150{,}000$ \\
CIFAR-10 & CNN & $0.26$M & $1$ & $2\times10^{-5}$ & $480$ & $120{,}000$ \\
CIFAR-10 & U-Net & $3.15$M & $0.5$ & $2\times10^{-4}$ & $480$ & $120{,}000$ \\
\bottomrule
\end{tabular}
\end{table}

Directional quantities are computed from $10{,}000$ test images per dataset ($2{,}048$ in Table~\ref{tab:vp}), with image indices and standardized noise draws shared by all models on the dataset; the principal directions are the eigenvectors of the training-set covariance.
The gain along direction $i$ is $\sum_n\langle\hat\varepsilon_n,v_i\rangle\langle\varepsilon_n,v_i\rangle/\sum_n\langle\varepsilon_n,v_i\rangle^2$.
The spectral norm is estimated without forming the Jacobian, by $60$ power iterations per image on a fixed subset of $64$ images.

\section{Additional Results}
\label{app:additional_results}

Table~\ref{tab:swap} gives the noise-prediction error at the four lowest evaluated noise levels when $x_0$-prediction is trained with the $\varepsilon$-loss.
The gain along noise-only directions is $0.995$ or higher in the MLPs and the CNN and $0.974$ in the U-Net.

\begin{table}[H]
\centering
\caption{Gain $g$ along noise-only directions at $\sigma=0.05$ and per-coordinate noise-prediction MSE at the four lowest evaluated noise levels ($\sigma=0.05$, $0.16$, $0.49$, $1.5$ for Fashion-MNIST and $0.05$, $0.20$, $0.79$, $3.2$ for CIFAR-10). Values are means over three seeds.}
\label{tab:swap}
\begin{tabular}{llll}
\toprule
Configuration & Prediction / loss & $g$ & MSE at the four lowest noise levels\\
\midrule
Fashion-MNIST, MLP & $\varepsilon$ / $\varepsilon$ & $0.425$ & $0.707$ / $0.294$ / $0.130$ / $0.039$\\
 & $x_0$ / $x_0$ & $1.000$ & $1.407$ / $0.220$ / $0.047$ / $0.011$\\
 & $x_0$ / $\varepsilon$ & $0.995$ & $0.697$ / $0.198$ / $0.055$ / $0.013$\\
\midrule
CIFAR-10, MLP & $\varepsilon$ / $\varepsilon$ & $0.124$ & $0.924$ / $0.898$ / $0.896$ / $0.894$\\
 & $x_0$ / $x_0$ & $1.000$ & $5.874$ / $0.430$ / $0.058$ / $0.009$\\
 & $x_0$ / $\varepsilon$ & $0.999$ & $1.416$ / $0.258$ / $0.081$ / $0.012$\\
\midrule
CIFAR-10, CNN & $\varepsilon$ / $\varepsilon$ & $0.785$ & $0.451$ / $0.192$ / $0.064$ / $0.017$\\
 & $x_0$ / $x_0$ & $1.001$ & $1.753$ / $0.224$ / $0.049$ / $0.009$\\
 & $x_0$ / $\varepsilon$ & $0.999$ & $0.896$ / $0.225$ / $0.061$ / $0.011$\\
\midrule
CIFAR-10, U-Net & $\varepsilon$ / $\varepsilon$ & $0.968$ & $0.300$ / $0.124$ / $0.039$ / $0.009$\\
 & $x_0$ / $x_0$ & $0.994$ & $0.476$ / $0.141$ / $0.040$ / $0.008$\\
 & $x_0$ / $\varepsilon$ & $0.974$ & $0.311$ / $0.125$ / $0.040$ / $0.009$\\
\bottomrule
\end{tabular}
\end{table}

Table~\ref{tab:controls} gives the controls of Sections~\ref{sec:main_observation}, \ref{sec:range_sweep}, and~\ref{sec:input_scaling}.

\begin{table}[H]
\centering
\caption{Controls on MNIST with $\varepsilon$-prediction, trained over $\sigma\in[0.05,15]$; values are means over three training seeds, and $\pm$ denotes the sample standard deviation. $g$ and $e$ are the gain and error along noise-only directions at $\sigma=0.05$, MSE is the per-coordinate noise-prediction error at $\sigma=0.05$, and the last column is the gain along the same directions at $\sigma=0.16$. The upper block changes the input scaling, through the data scale $\sigma_d$ or $c_{\mathrm{in}}=1/\sigma$; the second block changes the learning rate, which is $2\times10^{-5}$ for the default MLP and $2\times10^{-4}$ for the U-Net, and extends the training at the larger rate; the third block extends the training of the default MLP ($\sigma_d=1$; $300$ updates per epoch); the bottom block changes the width or the noise conditioning of the default MLP (Appendix~\ref{app:implementation}).}
\label{tab:controls}
\begin{tabular}{llccccc}
\toprule
Configuration & Epochs & $g$ & $e$ & $(1-g)^2$ & MSE & $g$ at $\sigma=0.16$\\
\midrule
MLP, $\sigma_d=0.31$ & $200$ & $0.254\pm0.000$ & $0.563$ & $0.556$ & $0.708$ & $0.703$\\
MLP, $c_{\mathrm{in}}=1/\sigma$ & $200$ & $0.921\pm0.001$ & $0.065$ & $0.006$ & $0.455$ & $1.008$\\
U-Net, $\sigma_d=1$ & $120$ & $0.997\pm0.006$ & $0.001$ & $0.000$ & $0.103$ & $1.003$\\
\midrule
MLP, learning rate $2\times10^{-4}$ & $200$ & $0.546\pm0.041$ & $0.242$ & $0.206$ & $0.541$ & $0.989$\\
 & $800$ & $0.724\pm0.022$ & $0.111$ & $0.076$ & $0.366$ & $0.900$\\
 & $1{,}600$ & $0.790\pm0.016$ & $0.075$ & $0.044$ & $0.312$ & $0.960$\\
 & $3{,}200$ & $0.832\pm0.017$ & $0.054$ & $0.028$ & $0.266$ & $0.950$\\
 & $6{,}400$ & $0.866\pm0.015$ & $0.039$ & $0.018$ & $0.238$ & $0.971$\\
 & $12{,}800$ & $0.885\pm0.019$ & $0.031$ & $0.013$ & $0.225$ & $0.982$\\
MLP, learning rate $6\times10^{-5}$ & $200$ & $0.465\pm0.002$ & $0.312$ & $0.287$ & $0.604$ & $1.051$\\
U-Net, learning rate $2\times10^{-5}$ & $120$ & $0.989\pm0.007$ & $0.002$ & $0.000$ & $0.112$ & $1.002$\\
\midrule
MLP, $\sigma_d=1$ & $100$ & $0.167\pm0.002$ & $0.703$ & $0.693$ & $0.816$ & $0.505$\\
 & $200$ & $0.352\pm0.002$ & $0.432$ & $0.420$ & $0.670$ & $1.012$\\
 & $400$ & $0.438\pm0.003$ & $0.330$ & $0.316$ & $0.615$ & $1.087$\\
 & $600$ & $0.514\pm0.005$ & $0.255$ & $0.236$ & $0.568$ & $0.986$\\
 & $800$ & $0.562\pm0.001$ & $0.208$ & $0.192$ & $0.531$ & $0.916$\\
\midrule
MLP, $4.6$ times the parameters & $200$ & $0.664\pm0.001$ & $0.138$ & $0.113$ & $0.498$ & $0.981$\\
MLP, FiLM & $200$ & $0.768\pm0.008$ & $0.082$ & $0.054$ & $0.495$ & $1.022$\\
MLP, learned input skip & $200$ & $0.700\pm0.000$ & $0.113$ & $0.090$ & $0.527$ & $0.984$\\
MLP, no noise condition or $c_{\mathrm{in}}$ & $200$ & $0.163\pm0.006$ & $0.789$ & $0.700$ & $0.896$ & $0.272$\\
\bottomrule
\end{tabular}
\end{table}

Table~\ref{tab:spectral_norm} reports the mean spectral norm $S(\sigma)$ of $J_{\hat\varepsilon}$ for the MNIST configurations and its endpoint ratio $R_S=S(\sigma_{\min})/S(\sigma_{\max})$. For data concentrated on a single point, $J_{\varepsilon^\star}=I/\sigma$, so the point-mass references are $1/\sigma$ and $\sigma_{\max}/\sigma_{\min}$.
In the training-range sweep of Section~\ref{sec:range_sweep}, $S(0.05)$ of the $\varepsilon$-prediction MLP is $21.48$ under single-level training ($21.95$ with $x_0$-prediction) and $13.84$, $13.78$, $10.21$, and $7.50$ for range ratios $3$, $10$, $60$, and $300$; the directional gain of the single-level $x_0$-prediction model uses two seeds.
The MLP has intermediate endpoint ratios for $v$-prediction and the EDM target, and the U-Net has similar ratios for all targets.

\begin{table}[H]
\centering
\caption{Mean spectral norm $S$ of the input Jacobian at $\sigma=0.05$ and endpoint ratio $R_S=S(0.05)/S(15)$ for MNIST models trained with the loss of their own target over $\sigma\in[0.05,15]$. Values are means $\pm$ sample standard deviations over three training seeds; the point-mass references are $20$ and $300$. For the U-Net, $v$-prediction and the EDM target give the same values, because the two targets differ only by the sign of the raw output and the output layer is initialized to zero.}
\label{tab:spectral_norm}
\begin{tabular}{cccc}
\toprule
Architecture & Prediction & $S(0.05)$ & $R_S$\\
\midrule
MLP & $\varepsilon$ & $7.50\pm0.05$ & $44.2\pm0.1$\\
MLP & $v$ & $10.75\pm0.03$ & $160.1\pm0.4$\\
MLP & EDM & $10.91\pm0.10$ & $162.4\pm1.4$\\
MLP & $x_0$ & $23.48\pm0.03$ & $352.2\pm0.5$\\
\midrule
U-Net & $\varepsilon$ & $22.17\pm0.07$ & $327.6\pm1.8$\\
U-Net & $v$, EDM & $21.85\pm0.41$ & $327.8\pm6.1$\\
U-Net & $x_0$ & $21.32\pm0.09$ & $319.9\pm1.4$\\
\bottomrule
\end{tabular}
\end{table}

Table~\ref{tab:vp} gives the variance-preserving control, with $x=\alpha x_0+\sigma\varepsilon$, $\alpha=(1-\sigma^2)^{1/2}$, and $\sigma\in[0.05,0.999]$, next to a variance-exploding control over $\sigma\in[0.05,1]$.
The two ranges have nearly equal point-mass reference ratios ($19.98$ and $20$).
The gap between the prediction targets of the MLP persists under the variance-preserving perturbation: the endpoint ratios $R_S$ are $4.6$ for $\varepsilon$-prediction and $23.8$ for $x_0$-prediction, against $21.6$ and $21.0$ for the U-Net.

\begin{table}[H]
\centering
\caption{Variance-exploding (VE) and variance-preserving (VP) controls on MNIST. The projection coefficient $r$ and the per-coordinate MSE are evaluated at $\sigma=0.05$ on $2{,}048$ test images; $R_S$ is the endpoint ratio of the spectral norm. Values are means $\pm$ sample standard deviations over three training seeds.}
\label{tab:vp}
\begin{tabular}{lllccc}
\toprule
Process & Architecture & Prediction & $r$ & MSE & $R_S$\\
\midrule
VE & MLP & $\varepsilon$ & $0.377\pm0.001$ & $0.545\pm0.001$ & $5.96\pm0.03$\\
VE & MLP & $x_0$ & $0.815\pm0.001$ & $0.723\pm0.008$ & $19.1\pm0.1$\\
\midrule
VP & MLP & $\varepsilon$ & $0.369\pm0.000$ & $0.553\pm0.001$ & $4.6\pm0.1$\\
VP & MLP & $x_0$ & $0.814\pm0.002$ & $0.785\pm0.009$ & $23.8\pm0.1$\\
VP & CNN & $\varepsilon$ & $0.870\pm0.014$ & $0.116\pm0.000$ & $16.0\pm1.4$\\
VP & CNN & $x_0$ & $0.890\pm0.003$ & $0.152\pm0.003$ & $20.9\pm0.3$\\
VP & U-Net & $\varepsilon$ & $0.896\pm0.009$ & $0.101\pm0.000$ & $21.6\pm0.4$\\
VP & U-Net & $x_0$ & $0.900\pm0.004$ & $0.120\pm0.005$ & $21.0\pm0.3$\\
\bottomrule
\end{tabular}
\end{table}

\end{document}